\documentclass[runningheads]{llncs}
\usepackage{tikz}
\usepackage{hyperref}
\hypersetup{
  hidelinks,
  pdftitle={Distilling Tabular Outlier Foundation Models into Efficient Logic Circuits},
  pdfauthor={Tim Katzke, Dehn Xu, Jonas Sternemann, Daniel Neider, Emmanuel M{\"u}ller}
}
\usepackage{doi}
\usepackage{booktabs}
\usepackage[T1]{fontenc}
\usepackage{graphicx}

\usepackage{subcaption}
\usepackage{adjustbox}
\usepackage{multirow}
\usepackage{wrapfig}
\usepackage{needspace}
\usepackage{booktabs}
\usepackage{pifont}
\usepackage{adjustbox}
\usepackage{amsmath}
\usepackage{todonotes}
\usepackage{orcidlink}

\begin{document}
\title{Distilling Tabular Outlier Foundation Models into Efficient Logic Circuits}
%
%
\author{
Tim Katzke\inst{1,2}\orcidlink{0009-0000-0154-7735}\thanks{Equal contribution.} \and
Dehn Xu\inst{1,2}\orcidlink{0009-0005-8457-8153}\protect\footnotemark[1] \and
Jonas Sternemann\inst{1}\orcidlink{0009-0003-0510-778X}\and
Daniel Neider\inst{1,2}\orcidlink{0000-0001-9276-6342}\and
Emmanuel Müller\inst{1,2}\orcidlink{0000-0002-5409-6875}}

\institute{TU Dortmund University, Dortmund, Germany\and
Research Center Trustworthy Data Science and Security, UA Ruhr, Germany\\
\email{\{tim.katzke, dehn.xu\}@tu-dortmund.de}
}
%
\authorrunning{T. Katzke et al.}
\maketitle              
\begin{abstract}

We study teacher-agnostic, output-only distillation of tabular foundation models for outlier detection. Our method trains a logic gate network on teacher scores for unlabeled target rows and compiles it into a standalone, dataset-specific circuit. Across four teachers and the 47 classical ADBench datasets, these circuits generally outperform TabM and XGBoost students in detection performance on unseen rows, often surpassing their own teachers. The compiled circuit shows the smallest inference parameter footprint (median 3.2 KiB across datasets and runs) and the lowest CPU latency of all three students. On 1,024-row batches, scoring is up to several thousand times faster than  its KV-cached teacher.

\keywords{Outlier detection \and Tabular foundation model  \and Knowledge distillation \and Differentiable logic.}
\end{abstract}

\section{Introduction}
\label{sec:introduction}
Tabular outlier detection aims to identify observations that deviate from a reference notion of normality and has numerous high-stakes applications, like clinical monitoring and financial fraud detection~\cite{ADBench}. Notably, both the patterns that characterize normal observations and the deviations of interest can vary markedly across datasets. This variability makes it difficult to select a suitable model, in particular when few or no outlier labels are available, and while small or contaminated normal data samples often further complicate the problem~\cite{ADBench}.

Tabular foundation models (TFMs) offer an alternative to optimizing a model separately for each dataset. After pretraining across diverse tasks, they can score new observations using reference data as context, without parameter updates.
Both general-purpose TFMs such as TabPFN~\cite{hollmann2025accurate} and dedicated outlier detection TFMs~\cite{ding2026zeroheroadvancingzeroshot,marszalek2026tacticnavigatingunknowntabular,shen2025fomo0dfoundationmodelzeroshot} have shown impressive zero-shot detection performance.
Their predictions can nevertheless be difficult to interpret~\cite{kluttermann2026fomo}, while their model size and context-dependent inference impose substantial deployment costs~\cite{tanna2026pocketfoundationmodelsdistilling}.

Knowledge distillation can reduce these costs by training a smaller student on a teacher’s predictions~\cite{hinton2015distillingknowledgeneuralnetwork}.
On tabular classification and regression benchmarks, distilling TFMs into students such as XGBoost~\cite{chen2016xgboost} and TabM~\cite{gorishniy2025tabm} has yielded smaller models with substantially faster inference, although the teachers generally retain an advantage in predictive performance~\cite{jeong2026distillationtabularfoundationmodels,tanna2026pocketfoundationmodelsdistilling}.
Distilling TFM outlier detectors into efficient standalone students remains underexplored, as do the effects of student architecture and distillation strategy on performance.

Differentiable logic gate networks (DLGNs) learn Boolean gates through continuous relaxations during training and can be compiled into discrete circuits for fast inference~\cite{petersen2022deep}. 
Recent work has accelerated training~\cite{yousefi2026mind}, simplified gate parameterization~\cite{ruettgers2025lightdifferentiablelogicgate}, and proposed input-anchored circuit topologies~\cite{an2026depth}. They have also shown first promising results for distilling autoencoder outlier scores on calorimeter images~\cite{gerlach2025rapidinferencelogicgate} and MLP predictions on tabular classification tasks~\cite{suh2026knowledge}.

\begin{figure}[tp!]
  \centering
  \includegraphics[width=\textwidth]{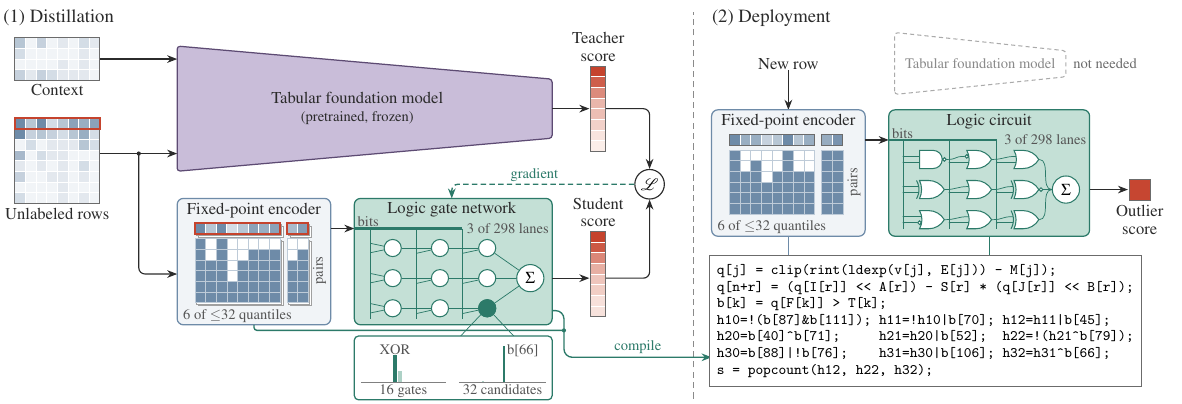}
  \caption{\textbf{Simplified schematic of our distillation and deployment pipeline.} (1) A context-conditioned tabular foundation model scores unlabeled rows; a logic gate network student learns to reproduce them. (2) At deployment, the logic student, compiled into a bit-packed C function, efficiently scores new rows based on integer and Boolean operations only, without depending on the teacher.}
  \label{fig:schematic}
\end{figure}

We extend this line of work to tabular outlier detection with ODD-LGN, a dataset-specific student distilled from a TFM's scores on unlabeled rows. As illustrated in Figure~\ref{fig:schematic}, the architecture combines a fixed-point encoder, an input-anchored logic gate network, and a readout that counts active rules. These components are compiled into a highly efficient and effective standalone detector. We evaluate ODD-LGN across four teachers on the 47 classical ADBench datasets~\cite{ADBench}, using both clean and outlier-contaminated reference contexts. ODD-LGN generally outperforms TabM and XGBoost students and often surpasses its teacher, while requiring substantially less parameter memory and scoring rows noticeably faster on a single CPU core.

\section{Related Work}

\paragraph{Tabular Outlier Foundation Models.}
General-purpose TFMs can score outliers without outlier-specific pretraining. For example, TabPFN can predict each of several selected features from the others and score each row by the mean absolute prediction error~\cite{ding2026zeroheroadvancingzeroshot}. Its unsupervised extension identifies low-likelihood rows by estimating successive feature conditionals~\cite{hollmann2025accurate}.
Among outlier-dedicated detectors, FoMo-0D pretrains on Gaussian-mixture detection tasks~\cite{shen2025fomo0dfoundationmodelzeroshot}, OutFormer broadens the synthetic priors through a self-evolving curriculum~\cite{ding2026zeroheroadvancingzeroshot}, and TACTIC studies outlier-specific priors under clean and contaminated reference contexts~\cite{marszalek2026tacticnavigatingunknowntabular}.
Our setting studies transferring such a TFM teacher's predictive performance into an efficient and dataset-specific standalone deployment model.

\paragraph{Distillation for Outlier Detection and TFMs.}

Prior work has trained students on the outlier scores of tabular detector ensembles~\cite{krvcmar2026knowledge} and autoencoders for real-time event detection~\cite{gerlach2025rapidinferencelogicgate}. 
TFMs can supply such training targets directly on new datasets without any outlier labels. TabPFN embeddings were also shown to capture similarities that are useful for nearest-neighbor prediction~\cite{koshil2024towards}.
ZEN and FOCUS exploit these similarities to score outliers by nearest-neighbor distance in frozen and one-class-adapted TabPFN embedding spaces, respectively, but still require the backbone during inference~\cite{bershtman2026adapting}.
For supervised tabular tasks, distillation into standalone tree-based and neural students is more established~\cite{jeong2026distillationtabularfoundationmodels,tanna2026pocketfoundationmodelsdistilling}.
Jeong et al.~\cite{jeong2026distillationtabularfoundationmodels} train XGBoost and TabM students on teacher predictions, retaining much of their teachers' predictive performance at lower inference cost.
It remains unclear how well these architectures and training strategies transfer to outlier detection and if the teacher advantages from supervised tasks persist.

\paragraph{Differentiable Logic Gate Networks.}
Differentiable logic gate networks (DLGNs) learn compositions of Boolean gates through continuous relaxations~\cite{petersen2022deep}. 
For tabular data, numerical features can be encoded as binary inputs using fixed or learned thresholds~\cite{yue2025regression}.
Developments in the logic-gate backbone include more compact gate parameterizations~\cite{ruettgers2025lightdifferentiablelogicgate}, input-anchored connections~\cite{an2026depth}, and Gumbel noise and straight-through estimation to reduce performance loss from discretizing the  gates~\cite{yousefi2026mind}.
At the readout, Petersen et al.~\cite{petersen2022deep} count active gates per class and logit transform such counts for regression. Yue and Jha~\cite{yue2025regression} instead learn a real-valued coefficient per output rule.
Which combination of encoder, backbone, and readout best suits tabular outlier detection and whether such a student can rival TabM and XGBoost in performance remains an open question.

\section{Problem Setting}
\label{sec:problem}

\paragraph{Target Domain and Data Regime.}
Let $P$ be a distribution over a fixed tabular feature space $\mathcal X$ and a latent label $Y\in\{0,1\}$, where $0$ denotes normality and $1$ an outlier.
For $P_y=P_{X\mid Y=y}$ and $\pi=P(Y=1)\in(0,1)$, the feature marginal is
\begin{equation}
    P_X=(1-\pi)P_0+\pi P_1.
    \label{eq:target-mixture}
\end{equation}
We consider disjoint reference, fitting, validation, and test observations. The teacher's reference context $\mathcal C$ is sampled from $P_0$ in the clean-context setting and from $P_X$ without filtering in the contaminated-context setting. In both settings, fitting and validation observations follow $P_X$, as does the test set. The outlier prevalence $\pi$ is unknown, and student fitting and model selection use no labels.

\paragraph{Context-Conditioned Teacher and Compilation Objective.}
Given $\mathcal C$, a frozen zero-shot teacher assigns each row $x$
a scalar score $t_{\mathcal C}(x)$, with larger values indicating
greater outlier evidence. Any fitted teacher preprocessing uses only
$\mathcal C\cup\mathcal D_{\mathrm{fit}}$ and is fixed thereafter. 
Teacher scores on $\mathcal D_{\mathrm{fit}}$ supervise the optimization process, while model selection is based on the student's agreement with the teacher on $\mathcal D_{\mathrm{val}}$.
The objective is an independent, compact student model that is competitive with the predictive behavior of $t_{C}$ on unseen, independent test set $\mathcal D_{\mathrm{test}}\sim P_X$, while improving properties like inference latency, model size, and analyzability.

\section{Methodology}
\label{sec:method}

We now introduce the \emph{Outlier Detection Distillation Logic Gate Network} (ODD-LGN) to specialize the contextual scorer $t_{\mathcal C}$ of Section~\ref{sec:problem} to a target dataset.
ODD-LGN assigns each row an integer outlier score by counting how many learned Boolean
rules fire:
\begin{equation}
    s(x)=r\!\left(g(e(x))\right)\in\{0,\ldots,W\}.
    \label{eq:hard-specialist}
\end{equation}
Here, $e:\mathcal X\to\{0,1\}^{p}$ encodes the row as Boolean fixed-point predicates, $g:\{0,1\}^{p}\to\{0,1\}^{W}$ evaluates $W$ logic lanes $h$, and $r(h)=\sum_{k=1}^{W}h_k$ gives each active lane one vote.
During distillation, an affine map expresses this count on the teacher's logit scale. After distillation, the count alone suffices to rank unseen rows.
Thus, the compiled model encodes features using integer arithmetic only, with subsequent computation limited to Boolean operations and integer readout.

\subsection{Fixed-Point Predicate Encoding}

The encoder maps where individual features lie in their fitting distribution and whether features that usually vary together still agree.
We retain the original features and impute missing values with means fitted on $\mathcal C\cup\mathcal D_{\mathrm{fit}}$. The remaining statistics are fitted on $\mathcal D_{\mathrm{fit}}$ alone, before the encoder is frozen prior to distillation.

Let $v_j$ be the imputed value of feature $j$, with fitting mean $m_j$ and standard deviation $d_j$, taking $d_j=1$ for a constant feature.
We choose integers $f\geq0$ and $w\geq2$. The precision $f$ targets approximately $2^f$ grid steps per fitting standard deviation, while the signed width $w$ sets the saturation bound $Q=2^{w-1}-1$.
Writing $R$ for nearest-integer rounding with ties to even, we define
\[
    \lambda_j=2^{f-R(\log_2 d_j)},\qquad
    q_j=\operatorname{clip}\!\left(
        R(\lambda_j v_j)-R(\lambda_j m_j),-Q,Q\right).
\]
Thus, each feature $j$ uses only a power-of-two scale and a fitted integer offset to place its transformed values $q_j$  on a shared integer grid $\{-Q,\ldots,Q\}$.

Two individually ordinary values can still form an unusual pair.
We select pairs of nonconstant quantized features in decreasing order of absolute fitting-set Pearson correlation, subject to a minimum absolute correlation.
For a retained pair $i<j$, let $\gamma\geq1$ be the ratio of the larger fitting standard deviation to the smaller. We multiply the less variable coordinate by $2^{R(\log_2\gamma)}$ to approximately match their scales.
These pairs each add one additional coordinate: their difference for positively correlated, and their sum for negatively correlated pairs.

We set $K$ candidate thresholds per feature (and $K'$ per pair coordinate), so that for each feature or pair coordinate $v$, the candidates are its fitting-set quantiles at levels $k/(K+1)$ for $k=1,\ldots,K$ ($K'$ for pairs).
We discard candidates equal to the fitting maximum, round the rest down, and retain each distinct integer threshold $\tau$ once. In increasing threshold order, the resulting bits $\mathbf{1}\{v>\tau\}$ form a thermometer encoding in which every threshold below $v$ is active.
Concatenating these bits gives the backbone its input $b=e(x)\in\{0,1\}^{p}$.

\subsection{Boolean Logic Backbone}

Given the predicate vector $b=e(x)$, the backbone evaluates $W$ Boolean rules in parallel, one per lane. We use an architecture based on differentiable logic networks \cite{petersen2022deep} with two-input logic gate blocks and an input-anchored topology as proposed in \cite{an2026depth}.
Each lane starts with a stem gate on two fixed predicates. At each of the next $L$ layers, a hidden gate combines a previous output with an original predicate, its anchor.
With $h_k^\ell$ for the state of lane $k$ at layer
$\ell$, we have
\[
    h_k^0=G_k^0(b_{i_k},b_{j_k}),\qquad
    h_k^\ell=G_k^\ell(h_k^{\ell-1},b_{a_{\ell k}}),
    \quad 1\leq\ell\leq L .
\]
Each gate $G_k^\ell$ selects one of the 16 two-input Boolean functions.
For each hidden gate, we draw a fixed list of $J$ candidate predicate indices uniformly with replacement and learn which one to use as its anchor $a_{\ell k}$. The selected anchor is shared across rows.
This gives a lane access to a fresh input at each depth while keeping its final vote traceable to at most $L+2$ distinct predicates.

For gate budget $B$, we use the largest even width $W$ satisfying $W\cdot(L+1)\leq B$. When $2W<p$, we allocate stem inputs as evenly as possible across encoder coordinates. Within each coordinate, we select thresholds at the midpoints of equally spaced rank intervals, then randomly pair the selected predicates across the stem.
The final lane states form the backbone output $g(b)=(h_1^L,\ldots,h_W^L)$.

\subsection{Count Readout and Score Scaling}

To fit the integer score $s(x)$ to the teacher, we set the value of one vote from the teacher's score range on $\mathcal D_{\mathrm{fit}}$. For teacher outputs in $[0,1]$ (after a sigmoid transformation, if necessary), let $z(x)$ be the log-odds of $t_{\mathcal C}(x)$ after clipping to $[10^{-6},1-10^{-6}]$.
Let $z_-$ and $z_+$ be the fitting extrema of $z$, and let $\sigma > 0$ be its standard deviation.
The score used for distillation, in teacher-logit units, is
\begin{equation}
    s_{\mathrm{logit}}(x)
    = z_-+\sigma c+\frac{z_+-z_-}{W}\,s(x).
    \label{eq:odd-score}
\end{equation}
At initialization, we set a scalar offset $c=0$, so the count levels span the fitting logit
range in equal steps. This value $c$ is the only learned readout parameter. For $z_+>z_-$, the affine map preserves the ordering of the counts, so $s(x)\in\{0,\ldots,W\}$ gives the same ranking on unseen data.
Equal vote weights let the compiled readout sum lane outputs with Boolean adders and apply a single scale and offset per row when returning the score in teacher-logit units.

\subsection{Distillation and Compilation}

We record one scalar teacher score for each observed fitting and validation row. Following logit regression~\cite{ba2014deep}, we minimize the mean of $((s_{\mathrm{logit}}(x)-z(x))/\sigma)^2$ over $\mathcal D_{\mathrm{fit}}$.
Through Eq.~\eqref{eq:odd-score}, each teacher target thus supervises how many rules should fire on that row.
In both context settings, we evaluate the same loss on $\mathcal D_{\mathrm{val}}$ using the normalization estimated from the corresponding fitting set.

Based on straight-through estimation~\cite{bengio2013estimating}, we train ODD-LGN with discrete forward choices, as studied for logic gates by Yousefi et al.~\cite{yousefi2026mind}. At each update, every gate deterministically selects its highest-logit function, and each hidden gate selects its anchor in the same way. Gate logits receive gradients through a softmax-weighted average of the 16 candidate gate outputs, and anchor logits through a corresponding average of the candidate predicate bits. The loss thus already evaluates the discrete circuit.
We optimize selection logits and readout offset $c$ with AdamW~\cite{loshchilov2019adamw} and restore the checkpoint with lowest validation MSE.

After training, ODD-LGN fixes its connections and logic gates into a logic circuit. The compiler then removes redundancies by replacing constant gates with their output values and pass-through gates with direct connections, as well as by merging duplicate gates. Any gate or threshold comparison that cannot affect the outlier score is dropped. Finally, the compiler combines the remaining thresholds, gates, and score calculation into a bit-packed and efficiency optimized C function (focusing on bit shifts and logic operators), that evaluates the decision logic for up to 64 rows at once and reproduces the trained model's outlier scoring.

\section{Experiments}

We now evaluate to which degree ODD-LGN can preserve useful outlier-detection behavior while reducing deployment costs. First, we analyze detection performance and teacher fidelity, before examining the corresponding trade-off regarding inference time, model size, and fitting cost. Finally, we assess the contribution of individual design choices and sensitivity to the student’s capacity parameters.

\subsection{Experimental Setting}

\paragraph{Data Regime.} We evaluate on the 47 classical ADBench~\cite{ADBench} datasets over ten random seeds. For each dataset/seed, we uniformly subsample to at most 50,000 observations without replacement and use a label-stratified 50:50 training/test split shared across methods. Within the training half, we randomly set aside a pool containing at most 10,000 observations (no more than half of the training rows), from which the teacher's reference context is selected. The context comprises at most 5,000 normal observations in the clean setting, or at most 5,000 observations without label filtering in the contaminated setting. The entire pool, including observations not selected as context, is never used to train students. The remaining training rows are split 80:20 into fitting and validation sets, which remain mixed in both settings. Contamination is inherited from the sampled data rather than imposed at a fixed rate. Labels are only used for benchmark construction and evaluation.

\paragraph{Methods and Configuration.} We distill FoMo-0D, OutFormer, TACTIC, and TabPFN 3.5~\cite{jager2026tabpfn} (using the outlier detection setting proposed by \cite{ding2026zeroheroadvancingzeroshot}) into ODD-LGN, TabM, and XGBoost. Additional competitors are ZEN/FOCUS, which retain frozen/adapted PFN backbones for TFM embedding-based detection, as well as per-dataset trained competitors, namely KNN~\cite{ramaswamy2000knn}, DVM-AD~\cite{nguyen2026dvmad}, Isolation Forest~\cite{liu2008isolation}, LOF~\cite{breunig2000lof}, ECOD~\cite{li2023ecod}, COPOD~\cite{li2020copod}, and HBOS~\cite{goldstein2012hbos}. The per-dataset detectors use their default configurations and train on the reference context, whereas students fit teacher scores on the fitting set.
Fitted on context plus fitting set, as per their respective defaults, FoMo uses quantile-based preprocessing and OutFormer standardized inputs, each with feature subsampling or rescaled padding to 100 dimensions; TACTIC uses min–max scaling and native feature handling. We select clean/contaminated TACTIC checkpoints and the corresponding ZEN/FOCUS configurations by context setting. Teachers remain frozen, with scores obtained in batches of at most 1,024, reused across students.

ODD-LGN uses $w=10$, $f=4$, $K=32$, $K'=8$, and at most 32 correlation-selected pairs.
Its budget of 896 gates yields 298 lanes
with a stem and two anchored hidden layers, 32 anchor candidates, and
its affine-scaled popcount readout. TabM uses 32 members and three
width-512 blocks. XGBoost uses its package-default regressor (using 100 trees, a max depth of 6, and $\eta=0.3$).
All students minimize squared error against clipped logit-transformed
teacher scores. ODD-LGN and TabM additionally standardize targets using
fitting-row statistics. ODD-LGN uses an AdamW learning rate of \(0.1\);
TabM uses \(10^{-3}\), with weight decay \(10^{-4}\) for both.
Neural training has a budget of 8,100 gradient updates, with early stopping
from epoch 50 with patience 40. Batch size is 128 for fitting sets
containing at most 4,096 rows, or 512 otherwise. Both neural students
restore the checkpoint that minimizes teacher score validation MSE.

\paragraph{Evaluation Protocol.}
We measure AUROC and AUPRC to evaluate detection performance, while student--teacher Spearman rank correlation is used to evaluate fidelity.
Unless otherwise noted, these results are presented in percent and are seed- and dataset-averaged (across 47 datasets and 10 seeds). Elo scores are centered at 1000 within each context and produced by fitting a Bradley--Terry model~\cite{bradley1952rank}, where for each dataset we consider all pairs of methods, calculate the difference in their AUROCs, and attribute wins and losses. Results differing by up to 0.1 percentage points (pp) are considered a draw.
To compare two models, we compute a 95\% paired bootstrap confidence interval of their seed-averaged score per-dataset differences (based on 100,000 bootstrap samples). Significance is indicated by an adjusted $p$-value less than 0.05, with Holm-corrected $p$-values.

Model size is the memory footprint of parameters required at inference in KiB (using 2-byte indices and 4-byte floats).
Inference time is measured by evaluating each model, in turn, on batches of 1,024 test set rows using one core of an Intel Core i9-10980XE CPU.
Model fitting time refers only to student training without teacher scoring. Both ODD-LGN and TabM are trained using PyTorch’s eager mode on one NVIDIA RTX A5000 GPU. XGBoost is trained on one CPU thread. Model size, fit time, and inference time are reported as medians over datasets, pooled over contexts and teachers where applicable.

\subsection{Experimental Results}

\paragraph{Detection Performance and Teacher Fidelity.}

\begin{table}[tb]
\centering
\caption{\textbf{Mean detection performance and teacher fidelity (10 seeds).} Mean $\pm$ standard deviation over seeds of the mean over datasets. \textbf{Bold}: best per block; \underline{underlined}: second best. 
Others: best value per column reported.
}
\label{tab:main}
\small
\setlength{\tabcolsep}{4pt}
\renewcommand{\arraystretch}{0.95}
\begin{adjustbox}{max width=\linewidth}
\begin{tabular}{ll r@{}l r@{}l r@{\,}l c r@{}l r@{}l r@{\,}l c}
\toprule
 & & \multicolumn{7}{c}{Clean context} & \multicolumn{7}{c}{Contaminated context} \\
\cmidrule(lr){3-9} \cmidrule(lr){10-16}
Teacher & Model & \multicolumn{2}{c}{AUROC $\uparrow$} & \multicolumn{2}{c}{AUPRC $\uparrow$} & \multicolumn{2}{c}{Elo [95\% CI] $\uparrow$} & Fid. & \multicolumn{2}{c}{AUROC $\uparrow$} & \multicolumn{2}{c}{AUPRC $\uparrow$} & \multicolumn{2}{c}{Elo [95\% CI] $\uparrow$} & Fid. \\
\midrule
\multirow{4}{*}{FoMo} & \textit{Teacher} & 83.0 & {\scriptsize$\pm$0.8} & 50.6 & {\scriptsize$\pm$1.3} & 982 & {\scriptsize[\phantom{0}920, 1044]} & -- & 66.7 & {\scriptsize$\pm$1.2} & 23.6 & {\scriptsize$\pm$1.0} & 854 & {\scriptsize[\phantom{0}768, \phantom{0}926]} & -- \\
 & ODD-LGN & {\fontseries{b}\selectfont 83.8} & {\scriptsize$\pm$0.8} & {\fontseries{b}\selectfont 55.9} & {\scriptsize$\pm$1.2} & {\fontseries{b}\selectfont 1078} & {\scriptsize[1017, 1143]} & 68.0 & {\fontseries{b}\selectfont 71.4} & {\scriptsize$\pm$1.5} & {\fontseries{b}\selectfont 28.2} & {\scriptsize$\pm$2.0} & {\fontseries{b}\selectfont 967} & {\scriptsize[\phantom{0}909, 1022]} & 63.3 \\
 & TabM & \underline{83.1} & {\scriptsize$\pm$0.6} & \underline{53.6} & {\scriptsize$\pm$1.3} & \underline{1028} & {\scriptsize[\phantom{0}974, 1085]} & 78.3 & \underline{69.6} & {\scriptsize$\pm$1.1} & \underline{26.3} & {\scriptsize$\pm$1.6} & \underline{928} & {\scriptsize[\phantom{0}863, \phantom{0}988]} & 74.1 \\
 & XGBoost & 81.8 & {\scriptsize$\pm$1.2} & 50.2 & {\scriptsize$\pm$2.5} & 953 & {\scriptsize[\phantom{0}897, 1010]} & 74.2 & 68.0 & {\scriptsize$\pm$1.5} & 23.0 & {\scriptsize$\pm$1.2} & 880 & {\scriptsize[\phantom{0}809, \phantom{0}942]} & 69.8 \\
\midrule
\multirow{4}{*}{OutFormer} & \textit{Teacher} & 82.9 & {\scriptsize$\pm$0.6} & 50.4 & {\scriptsize$\pm$1.3} & 974 & {\scriptsize[\phantom{0}917, 1031]} & -- & 66.7 & {\scriptsize$\pm$0.9} & 24.3 & {\scriptsize$\pm$0.6} & 843 & {\scriptsize[\phantom{0}769, \phantom{0}905]} & -- \\
 & ODD-LGN & {\fontseries{b}\selectfont 84.0} & {\scriptsize$\pm$0.8} & {\fontseries{b}\selectfont 55.8} & {\scriptsize$\pm$1.0} & {\fontseries{b}\selectfont 1059} & {\scriptsize[\phantom{0}995, 1128]} & 71.0 & {\fontseries{b}\selectfont 71.8} & {\scriptsize$\pm$0.7} & {\fontseries{b}\selectfont 28.0} & {\scriptsize$\pm$0.8} & {\fontseries{b}\selectfont 979} & {\scriptsize[\phantom{0}923, 1036]} & 68.6 \\
 & TabM & \underline{83.1} & {\scriptsize$\pm$0.7} & \underline{53.5} & {\scriptsize$\pm$1.1} & \underline{1031} & {\scriptsize[\phantom{0}974, 1090]} & 82.1 & \underline{68.8} & {\scriptsize$\pm$1.2} & \underline{27.1} & {\scriptsize$\pm$1.0} & \underline{913} & {\scriptsize[\phantom{0}847, \phantom{0}972]} & 79.3 \\
 & XGBoost & 81.6 & {\scriptsize$\pm$1.2} & 51.0 & {\scriptsize$\pm$1.8} & 953 & {\scriptsize[\phantom{0}893, 1011]} & 75.4 & 67.9 & {\scriptsize$\pm$1.3} & 24.9 & {\scriptsize$\pm$1.1} & 888 & {\scriptsize[\phantom{0}822, \phantom{0}946]} & 72.4 \\
\midrule
\multirow{4}{*}{TACTIC} & \textit{Teacher} & {\fontseries{b}\selectfont 85.1} & {\scriptsize$\pm$0.9} & 57.0 & {\scriptsize$\pm$1.9} & 1073 & {\scriptsize[1018, 1133]} & -- & 78.0 & {\scriptsize$\pm$0.4} & \underline{37.4} & {\scriptsize$\pm$1.2} & 1121 & {\scriptsize[1077, 1171]} & -- \\
 & ODD-LGN & \underline{85.0} & {\scriptsize$\pm$1.0} & {\fontseries{b}\selectfont 58.1} & {\scriptsize$\pm$2.3} & {\fontseries{b}\selectfont 1095} & {\scriptsize[1040, 1155]} & 80.1 & {\fontseries{b}\selectfont 78.3} & {\scriptsize$\pm$0.4} & \underline{37.4} & {\scriptsize$\pm$1.5} & {\fontseries{b}\selectfont 1145} & {\scriptsize[1088, 1211]} & 86.2 \\
 & TabM & 84.9 & {\scriptsize$\pm$1.1} & \underline{57.5} & {\scriptsize$\pm$2.4} & \underline{1087} & {\scriptsize[1043, 1138]} & 89.2 & \underline{78.2} & {\scriptsize$\pm$0.5} & {\fontseries{b}\selectfont 38.4} & {\scriptsize$\pm$1.4} & \underline{1141} & {\scriptsize[1095, 1195]} & 93.7 \\
 & XGBoost & 84.1 & {\scriptsize$\pm$1.4} & 55.4 & {\scriptsize$\pm$2.5} & 1041 & {\scriptsize[\phantom{0}990, 1097]} & 82.0 & 77.1 & {\scriptsize$\pm$0.4} & 35.6 & {\scriptsize$\pm$1.5} & 1088 & {\scriptsize[1037, 1146]} & 86.8 \\
\midrule
\multirow{4}{*}{TabPFN} & \textit{Teacher} & {\fontseries{b}\selectfont 83.7} & {\scriptsize$\pm$0.7} & 49.2 & {\scriptsize$\pm$1.4} & \underline{1015} & {\scriptsize[\phantom{0}959, 1073]} & -- & 69.6 & {\scriptsize$\pm$1.2} & 29.1 & {\scriptsize$\pm$0.6} & 940 & {\scriptsize[\phantom{0}879, \phantom{0}998]} & -- \\
 & ODD-LGN & 82.9 & {\scriptsize$\pm$0.7} & {\fontseries{b}\selectfont 51.6} & {\scriptsize$\pm$1.9} & 1006 & {\scriptsize[\phantom{0}945, 1067]} & 71.2 & {\fontseries{b}\selectfont 73.1} & {\scriptsize$\pm$1.1} & {\fontseries{b}\selectfont 32.9} & {\scriptsize$\pm$1.0} & {\fontseries{b}\selectfont 1011} & {\scriptsize[\phantom{0}953, 1071]} & 68.8 \\
 & TabM & \underline{83.1} & {\scriptsize$\pm$0.7} & \underline{49.3} & {\scriptsize$\pm$1.9} & {\fontseries{b}\selectfont 1026} & {\scriptsize[\phantom{0}977, 1076]} & 80.3 & \underline{71.8} & {\scriptsize$\pm$1.7} & \underline{31.0} & {\scriptsize$\pm$1.2} & \underline{1003} & {\scriptsize[\phantom{0}950, 1057]} & 77.3 \\
 & XGBoost & 81.5 & {\scriptsize$\pm$1.1} & 47.6 & {\scriptsize$\pm$2.3} & 949 & {\scriptsize[\phantom{0}897, \phantom{0}999]} & 74.5 & 69.8 & {\scriptsize$\pm$1.3} & 28.6 & {\scriptsize$\pm$0.9} & 964 & {\scriptsize[\phantom{0}906, 1020]} & 71.9 \\
\midrule
\multirow{5}{*}{} & ZEN & 83.7 & {\scriptsize$\pm$0.5} & 53.0 & {\scriptsize$\pm$0.9} & 1041 & {\scriptsize[\phantom{0}997, 1087]} & -- & {\fontseries{b}\selectfont 78.0} & {\scriptsize$\pm$0.6} & {\fontseries{b}\selectfont 39.2} & {\scriptsize$\pm$1.4} & {\fontseries{b}\selectfont 1119} & {\scriptsize[1067, 1178]} & -- \\
 & FOCUS & \underline{84.6} & {\scriptsize$\pm$0.5} & {\fontseries{b}\selectfont 56.2} & {\scriptsize$\pm$1.1} & {\fontseries{b}\selectfont 1094} & {\scriptsize[1044, 1149]} & -- & \underline{77.9} & {\scriptsize$\pm$0.6} & \underline{38.5} & {\scriptsize$\pm$1.2} & 1109 & {\scriptsize[1060, 1165]} & -- \\
 & KNN & 83.6 & {\scriptsize$\pm$0.3} & 49.8 & {\scriptsize$\pm$0.9} & 1041 & {\scriptsize[\phantom{0}990, 1094]} & -- & 76.6 & {\scriptsize$\pm$1.1} & 36.5 & {\scriptsize$\pm$1.2} & \underline{1113} & {\scriptsize[1057, 1176]} & -- \\
 & DVM-AD & {\fontseries{b}\selectfont 84.9} & {\scriptsize$\pm$0.8} & \underline{53.5} & {\scriptsize$\pm$1.4} & \underline{1072} & {\scriptsize[1012, 1138]} & -- & 69.1 & {\scriptsize$\pm$0.9} & 28.3 & {\scriptsize$\pm$1.0} & 956 & {\scriptsize[\phantom{0}896, 1012]} & -- \\
 & Others (max) & 81.2 & {\scriptsize$\pm$0.4} & 47.5 & {\scriptsize$\pm$0.9} & 942 & {\scriptsize[\phantom{0}887, \phantom{0}995]} & -- & 76.2 & {\scriptsize$\pm$0.5} & 38.2 & {\scriptsize$\pm$0.7} & 1050 & {\scriptsize[\phantom{0}988, 1120]} & -- \\
\bottomrule
\end{tabular}
\end{adjustbox}
\end{table}

As reported in Table~\ref{tab:main}, ODD-LGN achieves higher mean AUROC, AUPRC, and Elo than XGBoost in all eight teacher–context combinations. It also outperforms TabM on all three measures, with two exceptions. TabM achieves higher AUROC and Elo with TabPFN under clean context and higher AUPRC with TACTIC under contaminated context. 
Yet ODD-LGN has lower teacher fidelity than both students in every setting, while achieving better detection performance than either alternative in general.

ODD-LGN also frequently outperforms its own teacher, whereas teachers generally retain an advantage on supervised TFM distillation benchmarks~\cite{jeong2026distillationtabularfoundationmodels,tanna2026pocketfoundationmodelsdistilling}.
Specifically, it improves mean AUROC in six of eight combinations and mean AUPRC in seven, matching the teacher in the remaining AUPRC comparison to the reported precision. Under contaminated context, it improves AUROC over all teachers, with the largest gains for OutFormer (+5.1 pp) and FoMo (+4.7 pp). 
With TACTIC, the strongest teacher in both settings, ODD-LGN attains the highest observed Elo among all methods (1095 clean, 1145 contaminated). 
It also exceeds every baseline detector in mean AUROC in both settings and achieves the highest clean-context AUPRC (58.1). Under contamination, ZEN leads on AUPRC with 39.2, compared with 37.4 for TACTIC-trained ODD-LGN.

Using TACTIC, the teacher setup with the highest detection performance across all students, we now quantify the trade-offs between detection performance, model size, and inference latency across students and assess our individual design choices through ablation and sensitivity analyses.

\paragraph{Quality--Cost Trade-offs.}

\begin{figure}[tb!]
  \centering
  \includegraphics[width=\textwidth]{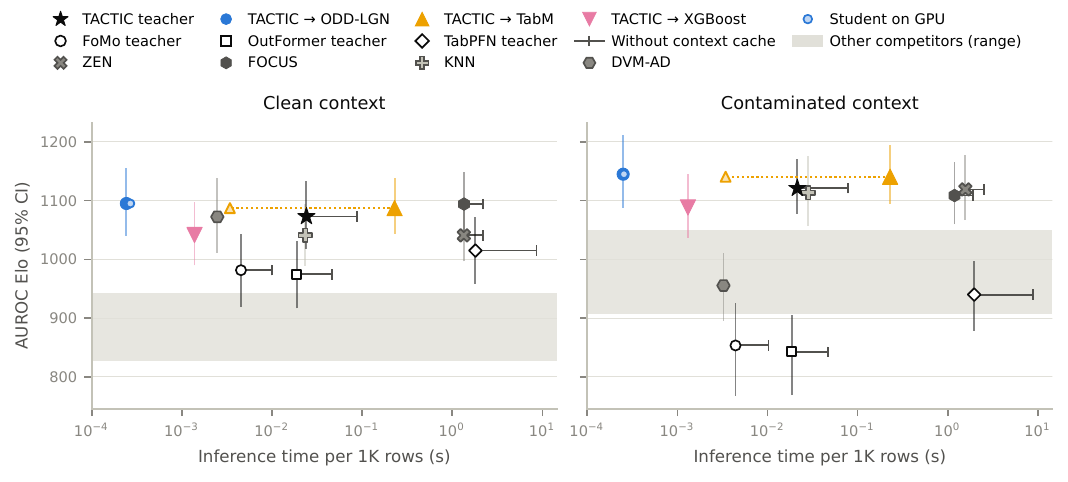}
  \caption{\textbf{AUROC Elo against inference time in seconds (log scale).} The competitors (gray symbols) and the other teachers appear in both panels. Pale markers: students on GPU; horizontal whiskers: teachers without context cache; gray band: Elo range of the other competitors; vertical bars: bootstrap 95\% CI.}
  \label{fig:elo_vs_latency}
\end{figure}

Among the three students, ODD-LGN is both the smallest and fastest at inference. During inference, ODD-LGN uses 3.2~KiB in model parameters and 0.24~\textmu s per row, compared to 45.0~KiB and 1.38~\textmu s for XGBoost and 2,665~KiB and 228.9~\textmu s for TabM. However, training takes longer for ODD-LGN, with a median of 16.6~s compared to 9.8~s for TabM and 0.08~s for XGBoost. Each training step in ODD-LGN consists of many small GPU operations. This training time is dominated by kernel-launch overhead rather than computation. Therefore, using CUDA graphs for the training steps removes this overhead without changing the trained model, resulting in a speedup of $\approx 6.9\times$.

We varied the number of lanes and hidden layers in ODD-LGN to observe the trade-off between prediction performance and model costs. Detection performance is largely unaffected by model capacity, as our hyperparameter sensitivity analysis later also shows. Across a range of model sizes from 1.7 to 6.5~KiB, model capacity is paid for mostly at training, with fit time growing up to $3.36\times$, while inference time changes by at most 18\% and barely depends on the depth. Therefore, the default sits at the sweet spot in terms of quality and cost.

Figure~\ref{fig:elo_vs_latency} depicts the relationship between speed advantage and detection performance.
In both context settings, the TACTIC-trained ODD-LGN required approximately one-hundredth of the time that TACTIC needed to score 1,024 rows with its context KV-cached (and less than 1/7,000 of TabPFN's), while achieving the highest AUROC Elo in both contexts. Although the TabM student demonstrates improved inference time on GPU, it does not surpass ODD-LGN or XGBoost in inference speed. In fact, for ODD-LGN on GPU, the majority of the time is dominated by data transfer overhead. When the data already resides on the GPU, scoring takes 0.062~\textmu s per row instead of 0.258~\textmu s.

\paragraph{Ablations and Sensitivity.}

\begin{figure}[t]
\centering
\includegraphics[width=\linewidth]{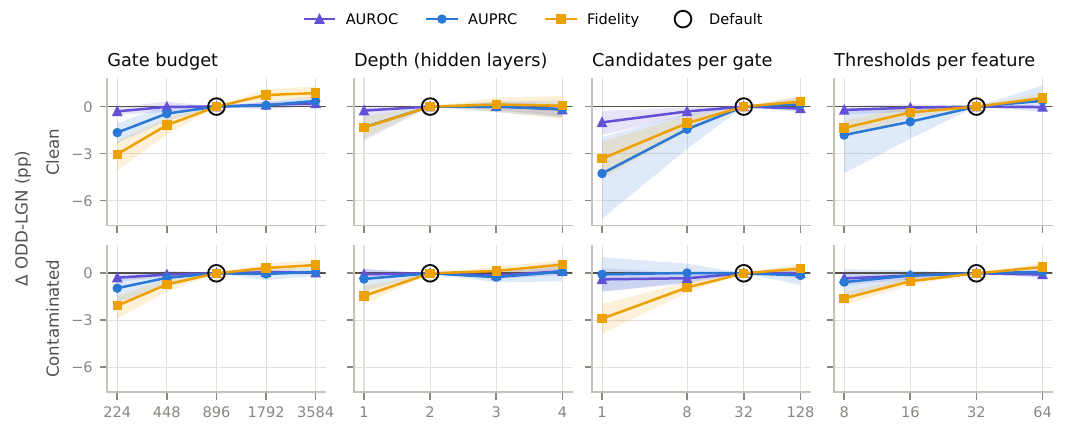}
\caption{\textbf{Hyperparameter sensitivity of ODD-LGN 
(TACTIC teacher).}
We report detection performance and teacher fidelity as in the
main experiments. One hyperparameter is varied at a time,
with all others held at their default.}
\label{fig:sensitivity}
\end{figure}

\begin{wraptable}[18]{r}{0.47\linewidth}
\centering
\definecolor{abdowncolor}{HTML}{B03A2E}
\definecolor{abyescolor}{HTML}{6A9A3A}
\definecolor{abnocolor}{HTML}{E08A2C}
\newcommand{\abdown}[1]{\textcolor{abdowncolor}{$#1$}}
\newcommand{\abyes}{\textcolor{abyescolor}{\ding{52}}}
\newcommand{\abno}{\textcolor{abnocolor}{\ding{56}}}
\newcommand{\abzero}{$\phantom{+}0.0$}
\newcommand{\abrot}[1]{\rotatebox[origin=lb]{90}{\scriptsize\shortstack[l]{#1}}}
\caption{\textbf{Ablation of ODD-LGN (TACTIC teacher)}. Variants show changes in percentage points to the default. \textcolor{abdowncolor}{Red}: significant decrease.}
\label{tab:ablation-components}
\footnotesize
\setlength{\tabcolsep}{1.6pt}
\setlength{\aboverulesep}{1.2pt}
\setlength{\belowrulesep}{1.2pt}
\begin{adjustbox}{max width=\linewidth}
\begin{tabular}{@{}l@{\hspace{4pt}}cc@{\hspace{4pt}}cc@{\hspace{4pt}}cccccc@{}}
\toprule
& \multicolumn{2}{c}{Clean} & \multicolumn{2}{c}{Contam.}
  & \multicolumn{6}{c}{Configuration} \\
\cmidrule(lr){2-3}\cmidrule(lr){4-5}\cmidrule(lr){6-11}
Variant & \abrot{AUROC} & \abrot{AUPRC} & \abrot{AUROC} & \abrot{AUPRC}
  & \abrot{pair\\bits} & \abrot{fixed-point\\thresholds}
  & \abrot{anchored\\wiring} & \abrot{original\\param.} & \abrot{popcount\\readout} & \abrot{logit\\MSE} \\
\midrule
{\fontseries{b}\selectfont ODD-LGN} & {\fontseries{b}\selectfont 85.0} & {\fontseries{b}\selectfont 58.1} & {\fontseries{b}\selectfont 78.3} & {\fontseries{b}\selectfont 37.4} & \abyes & \abyes & \abyes & \abyes & \abyes & \abyes \\
\midrule
\multicolumn{11}{@{}l}{{\fontseries{b}\selectfont Encoding}} \\
\hspace{.7em}no pair bits & $-0.4$ & $-1.5$ & $-0.2$ & $-0.6$ & \abno & \abyes & \abyes & \abyes & \abyes & \abyes \\
\hspace{.7em}float thr. & $+0.2$ & \abzero & \abzero & $-0.2$ & \abyes & \abno & \abyes & \abyes & \abyes & \abyes \\
\hspace{.7em}learned thr. & \abdown{-3.0} & \abdown{-6.0} & $-1.6$ & $-0.2$ & \abyes & \abno & \abyes & \abyes & \abyes & \abyes \\
\addlinespace[2pt]
\multicolumn{11}{@{}l}{{\fontseries{b}\selectfont Backbone}} \\
\hspace{.7em}rand.\ wiring & \abdown{-0.9} & \abdown{-3.0} & $-0.4$ & $-0.2$ & \abyes & \abyes & \abno & \abyes & \abyes & \abyes \\
\hspace{.7em}light param. & $-0.1$ & $+0.2$ & $+0.1$ & $+0.7$ & \abyes & \abyes & \abyes & \abno & \abyes & \abyes \\
\addlinespace[2pt]
\multicolumn{11}{@{}l}{{\fontseries{b}\selectfont Readout}} \\
\hspace{.7em}int8 readout & $-0.4$ & $-0.5$ & $-0.1$ & $+0.1$ & \abyes & \abyes & \abyes & \abyes & \abno & \abyes \\
\hspace{.7em}float readout & $-0.4$ & $-0.5$ & $-0.1$ & $+0.2$ & \abyes & \abyes & \abyes & \abyes & \abno & \abyes \\
\addlinespace[2pt]
\multicolumn{11}{@{}l}{{\fontseries{b}\selectfont Loss}} \\
\hspace{.7em}Raw MSE & $-0.1$ & $-2.1$ & $-0.2$ & $-0.9$ & \abyes & \abyes & \abyes & \abyes & \abyes & \abno \\
\hspace{.7em}pairwise & \abdown{-1.8} & \abdown{-11.4} & $-0.9$ & $-4.2$ & \abyes & \abyes & \abyes & \abyes & \abyes & \abno \\
\hspace{.7em}listwise &\abdown{-1.9} & $-2.2$ & $-1.0$ & \abzero & \abyes & \abyes & \abyes & \abyes & \abyes & \abno \\
\bottomrule
\end{tabular}
\end{adjustbox}
\end{wraptable}

We now analyze the impact of the different components of our proposed methodology as reported in Table~\ref{tab:ablation-components}.
Removing the predicates that encode departures from pairwise feature correlations lowers both metrics in both context settings.
Fixed floating-point thresholds perform similarly to the fixed-point encoding, while deviating from integer arithmetic, and learning thresholds on individual features yields a larger decline under clean context.
Random wiring between logic gates without input-anchoring also lowers clean-context performance significantly. Using the light gate parameterization \cite{ruettgers2025lightdifferentiablelogicgate} instead of the original parameterization proposed by Petersen et al. slightly improves three of four metrics. As a drop-in alternative, it can also reduce training cost, while both parameterizations compile to the same two-input gates. Learning an integer or floating-point weight per lane offered no consistent predictive gain, supporting equal votes, for which ranking requires only a count.

We also compare three alternatives to pointwise regression on teacher logits.
Raw MSE fits the teacher's scores directly. 
A RankNet-style pairwise loss learns which of two rows the teacher ranks higher~\cite{burges2005ranknet}, and a ListNet-style loss matches teacher and student softmax distributions by cross-entropy~\cite{cao2007learning}.
Logit MSE matches or exceeds all three on all reported metrics.
For TabM, these objectives also consistently yielded the same or lower mean performance values.

Figure~\ref{fig:sensitivity} shows the effect of varying gate budget, the number of hidden layers at fixed budget, the number of candidate anchors per hidden gate, and the number of candidate quantile thresholds per feature.
Detection performance generally stays robust, and increasing any of the four beyond its default yields little gain in either context setting.
Reducing them tends to lower fidelity, particularly when a single candidate fixes each hidden gate's anchor before training.
Notably, the default student already matches or exceeds TACTIC (Table~\ref{tab:main}), making its robustness to such reductions especially relevant.
Under contamination, even simpler students retain near-original AUROC and AUPRC, indicating that their scoring mechanism remains useful as teacher agreement on unseen rows declines.

\section{Conclusion}

We introduced a teacher-agnostic distillation approach for our logic gate network architecture ODD-LGN, which compiles a compact, dataset-specific logic circuit from a tabular foundation model’s outlier scores on unlabeled rows. Across clean and contaminated reference contexts, ODD-LGN often surpassed its teacher on unseen observations and generally outperformed TabM and XGBoost, while also being the smallest in model size and fastest in inference latency. Both alternative students reproduced the teacher’s rankings more faithfully, illustrating why fidelity alone can be misleading for student selection when labels are unavailable.

\begin{credits}
\subsubsection{\ackname} This research was in part funded by the Research Center Trustworthy Data Science and Security (\url{https://rc-trust.ai}), one of the Research Alliance centers within the University Alliance Ruhr (\url{https://uaruhr.de}).

\end{credits}

\WFclear

\begingroup
\bibliographystyle{splncs04}
\bibliography{references_arxiv}
\endgroup

\end{document}